\documentclass[letterpaper]{article} 
\PassOptionsToPackage{hyphens}{url}
\usepackage{arxiv-minimal}  
\usepackage{url}  
\usepackage{graphicx} 
\usepackage{natbib}  
\usepackage{caption} 
\usepackage{algorithm}
\usepackage{algorithmic}

\usepackage{booktabs}

\usepackage{diagbox}

\title{Encoding Move Recommendations using Hanabi Hints}
\author {
    Yongtai Wan
}
\affiliations{
    The Lawrenceville School\\
    2500 Main Street\\
    Lawrenceville, NJ 08648 USA\\
    +1(609) 912-6488\\
    ywan28@lawrenceville.org
}

\begin{document}

\maketitle

\begin{abstract}
Hanabi allows only rank and color hints.
However, the choice among legitimate hints can carry a conventional message.
We generalize \cite{cox2015}'s Recommendation Strategy
from 5-player only to 3-, 4-, and 5- player games
without permitting non-official zero-card hints.
Across 500 seeded simulations per setting,
our Simple Recommendation strategy achieved mean scores of 23.55, 23.65, and 23.03.
We also introduced a more complex and stateful 3-player Dynamic Recommendation strategy,
which achieved mean score of 24.59 with 77.0\% perfect games;
compared with 24.94 for a heuristic full-information benchmark.
Our results show that
positional distinctions among legitimate hints can support simple, compact, high-performing recommendation conventions
that are possible for human players to master.
\end{abstract}

\begin{links}
    \link{Code}{https://github.com/yongtaiwan/hanabi}
    \link{Demo}{https://lab.yongtai.wan.camp}
\end{links}

\section{Introduction}\label{introduction}
Hanabi is a cooperative card game
in which each player sees their teammates’ cards but not their own.
The group aims to build one firework in each of 5 colors,
playing ranks 1 through 5 in order.
Players may communicate only through legitimate hints.
And the shared bank contains at most 8 hint tokens.
Strong play therefore depends on both planning and the efficient exchange and analysis of information between players.

The rest of this paper is organized as follows:
after positioning the prior work and summarizing its hat-guessing construction,
we present the rules and terminology.
We then describe the Simple Recommendation top-down,
isolate only the player-count differences,
and present the Dynamic Recommendation.
Simulation method precedes results;
implementation and future work are discussed separately.

\section{Overview of the Rules of Hanabi}\label{overview-of-the-rules-of-hanabi}

We give a brief overview of the rules here.
The full official rule is at \cite{rules}.

\subsection{Game setup and public information}\label{game-setup-and-public-information}

We use the standard 5-color, 50-card deck without a rainbow color.
Every card has 2 attributes:
a color in $\{\mbox{white}, \mbox{red}, \mbox{yellow}, \mbox{green}, \mbox{blue}\}$ and a rank in $\{1, 2, 3, 4, 5\}$.
Each color contains 3 1s, 2 2s, 2 3s, 2 4s, and one 5.
Each player starts with 5 cards in 2- and 3-player games and 4 cards in 4- and 5-player games, drawn from a shuffled deck.
Unlike most other card games,
Hanabi is collaborative, not competitive.
Players sit in a circle,
and can see all other teammates' hands but \emph{not} their own hands.

A game begins with 8 hint tokens and 3 fuse tokens.
The 5 firework stacks, discard pile, hint tokens, and fuse tokens are visible to everyone.
The remaining drawing deck is facing down.
However, the number of cards in the deck is known to everyone.
A starting player is chosen.
And turns then proceeds clockwise.

\subsection{Turn moves and card drawing}\label{turn-moves-and-card-drawing}

On each turn, a player takes exactly one of the following moves:

\begin{description}

\item[Hint]
When there are hint tokens,
the player may spend one token to choose one teammate and name one rank or one color that appears in that teammate's hand.
The hint giver must identify every card with the same rank or color, and no card without it.

\item[Play]
The player chooses one card in their hand without looking at it,
and announces to play that card.
A 1 begins an empty firework;
any other card succeeds only when its rank is exactly one higher than the current top card of the same color.
A successful card is added to that firework.
An unsuccessful card enters the discard pile and costs one fuse.
Successfully playing a 5 completes the firework of that color,
and gains a bonus hint token for the team when there are less than 8 tokens.

\item[Discard]
When there are less than 8 hint tokens,
the player may gain one token for the team by choosing one card in their hand without looking at it,
and announces to discard that card,
and place it in the discard pile.

\end{description}

After every play or discard, successful or not, the player draws one
replacement card if the deck is nonempty.

\subsection{End of game and scoring}\label{end-of-game-and-scoring}

The game ends in one of the following situations with score:

\begin{itemize}

\item
0, when all 3 fuses are lost.

\item
25 (perfect), when all 5 fireworks reach rank 5.

\item
The sum of the highest rank of all 5 colors (partially) finished.
When the draw deck is empty,
the game enters the final round,
in which each player,
including the player who drew the last card,
takes exactly one more turn.
\end{itemize}

In Hanabi, players collaborate to pursuit a high score.
Their performance is usually measured
by the average score or the win rate (\% of games scoring 25).

\subsection{Rule subtleties and implications}\label{rule-subtleties-and-implications}

The official rule does not specify where in the hand a new drawn card should be put.
Most Hanabi online games and previous work assume that
the new card enters the rightmost position.
And we simply follow that convention.
Note that flexibility allowed here could be abused to convey extra information to team members and could be leveraged intentionally or unintentionally by human players playing in person.

The game engine we built follow all the subtleties of the rules discussed in \cite{odwyer}.

\section{Related Work}\label{related-work}

\subsection{Studies on human players' performance}\label{studies-on-human-players-performance}

\cite{yao2025} collected 54,977 human-played Hanabi games from boardgamegeek.com.
Their statistics figures showed:
\begin{itemize}
\item
human players' median score in 3-, 4-, and 5-player games is roughly 20, 20, and 19 respectively;
\item
human players achieve the perfect score in 3-, 4-, and 5-player games around 7\%, 6\%, and 4\% respectively.
\end{itemize}

\cite{hanabi-league} posts statistics on Hanabi games played by a group of ``serious'' players.
The data shows a win rate of 78.1\% in 269 3-player games, 71.2\% in 104 4-player games, and 75.0\% in 8 5-player games.

\subsection{Conventions that are possible for human players}\label{conventions-that-are-possible-for-human-players}

Inspired by the hat guessing game,
\cite{cox2015} presented 2 Hanabi strategies to pass information about all other players' hands as a number in $[0, 7]$,
and encode the number using 8 unambiguous hints.
In their Recommendation Strategy, the number tells other players which card to play or discard.

\cite{odwyer} implemented several Hanabi playing bots,
of which the ``SmartBot'' keeps track of all the information received about each card in all players' hands,
and then applies some heuristic to determine the best moves of each turn.
``SmartBot'' achieved average score / win rate of 23.30 / 19.54\%, 22.44 / 4.56\%, and 20.69 / 0.08\% for 3-, 4-, and 5-player games respectively.

\cite{bouzy2017} generalized the conventions in \cite{cox2015} to apply to 2/3/4/5-player games
and simulated results with 3/4/5 cards per each player.
However, their work assumed a variant of Hanabi rule
in which a player is allowed to give zero-card hints to other players.
e.g. ``There are no green cards in your hand.''
This assumption makes the game significantly easier
by always allowing 10 different and unambiguous hints to any player.
And this relaxed rule is not assumed in any other related work we surveyed.

\cite{hgroup} is a living collection of different strategies and conventions designed by expert players for serious human players.
\cite{dizdarevic2025} collected 46,525 3-player games from hanab.live 
where players followed H-Group conventions at varying levels and styles,
and showed these statistics on the score:
min - 2, max - 25, mean - 22.94, median - 23, std dev - 2.10.
However, to our best knowledge,
no published study has evaluated the complete H-Group framework as a fixed algorithm over random deals for 3-, 4-, and 5-player standard Hanabi.
Moreover, there are currently 25 levels of the system,
which makes its complexity closer to a bidding system in Bridge than a common board-game convention.
And unlike other conventions or strategies
that deterministically decide what move a player should take,
it relies heavily on contextual inference and common knowledge of conventions.
And without perfect inter-understanding between players,
miscommunication can easily happen to cause misplays.

\cite{perrotin2025} studied Hanabi from the perspective of epistemic logic rather than reinforcement learning.
The work formalizes how players' knowledge evolves during a game,
including knowledge about what other players know and common knowledge among groups of players.
This perspective is relevant to convention-based play
because conventional meanings can only be decoded
when the underlying strategy and observed moves are shared knowledge.
However, the work focuses on formally representing knowledge and reasoning
rather than designing or evaluating a high-scoring Hanabi convention.

\subsection{Strategies for bot players}\label{strategies-for-bot-players}

\cite{cox2015} also presented an Information Strategy,
in which the encoded number $[0, 7]$ targets a card in every other player's hand
that is most likely playable from public information.
And then the number encodes whether that card is ``dead'',
or which color/rank it may be.
The strategy is quite complicated.
And it requires each player to remember all the public information about every card during the game process.
Therefore it is essentially only executable by bots.

Based on the Information Strategy in \cite{cox2015},
\cite{wu} developed a high-performing strategy in Rust,
achieving average score / win rate of 24.79 / 84.48\%, 24.94 / 95.05\%, and 24.92 / 94.04\% for 3-, 4-, and 5-player games respectively.

\cite{bouzy2017} also implemented the Information Strategy in \cite{cox2015}
and used a depth-1 tree search on top of the Recommendation/Information Strategy to achieve even better results of over 90\% win rate.
However, they mentioned that
tree searching uses a significant amount of CPU time (10s per move),
and is therefore slow for even bots to execute,
and impossible for human players.

\cite{bard2020} proposed Hanabi as a benchmark for cooperative multi-agent AI,
emphasizing the challenges created by partial observability, restricted communication, and reasoning about other players' beliefs and intentions.
They also introduced the Hanabi Learning Environment and an experimental framework for evaluating algorithmic agents.
Their work helped establish Hanabi as a standard testbed for cooperative AI research,
but did not propose a human-executable communication convention of the kind studied here.

\cite{lerer2020} proposed an online search algorithm SPARTA.
They applied it to a reinforcement learning blueprint trained in self-play
and achieved average score / win rate for 3-, 4-, and 5-player games:
24.61 / 74.5\%, 24.49 / 64.2\%, 23.91 / 32.9\%.
However, these search procedures require belief tracking and large numbers of policy evaluations,
and are intended as computational methods rather than unaided human conventions.

\cite{bredell2025} encoded a subset of H-Group principles%
---chop, saves, play hints, focus, prompts/finesses, etc.%
---as augmented cooperative actions for MARL.
Instead of trying to achieve the best score,
they systematically analyzed and proved the benefits of introducing human conventions to Hanabi playing agents.

\subsection{Our contributions}\label{our-contributions}

Our work is closest to the strategies proposed in \cite{cox2015} and \cite{bouzy2017},
based on the hat guessing idea.
Unlike learned or search-based agents,
we seek a fixed convention
that can be followed without online search or policy inference.
Unlike Bouzy's generalized results,
we retain the standard rule
that every rank or color hint must identify at least one card in the recipient's hand.
Unlike H-Group,
whose clue meanings may depend on a large hierarchy of contextual conventions,
our Simple Recommendation strategy uses a small fixed decoding rule,
and requires each player to only remember one current recommendation per player.
Our principal contribution is
to gain additional signaling capacity under the official Hanabi hint rule
by distinguishing hints that touch the leftmost card from those that do not.
Another idea we contributed is
to analyze the strength of the hint to give with the convention,
and compare that with the risk of the alternative move--discard,
and decide whether to hint or discard comprehensively.
With those, our Simple Recommendation strategies work similarly for 3-, 4-, and 5-players,
and achieve the top performance
among all previous strategies that are practical for human players.

We also develop Dynamic Recommendation,
a more complex 3-player strategy,
yet still playable by well trained human players with good memories.
We show in simulations
that it achieves similar performance to the state-of-the-art best Hanabi strategies
that are designed for bots.

\section{Terminology and definitions}\label{terminology-and-definitions}

\subsection{Shared terminology and notation}\label{shared-terminology-and-notation}

\begin{description}

\item[Player position]
In an $N$-player game,
an integer $i \in [0, N-1]$ denotes the $i$-th position in the clockwise direction from the current player.
Thus the players are $P_0, \ldots, P_{N-1}$, where $P_{N-1}$ is the previous player to $P_0$.

\item[Card index]
Cards in a player's hand from left to right from the point of view of that player have index
$C_1,\ldots,C_4$, and $C_5$ (only in 3-player games).

\item[Card type]
A card is decided to have one of these mutually exclusive types in order:

    \begin{description}
    
    \item[Useless]
    A card that cannot increase the score
    because its rank and color are already played,
    or because all copies of a required lower rank have been lost.
    This includes \cite{cox2015}'s \emph{dead cards}.

    \item[Playable]
    A card that can be successfully played in the current game state, as in \cite{cox2015}.

    \item[Critical]
    A card that is neither useless nor playable,
    and is the last remaining copy of its rank and color.
    Losing it reduces the maximum obtainable score.
    This is a restricted use of \cite{cox2015}'s \emph{indispensable} category.

    \item[Dispensable]
    Any remaining card.
    Losing this copy does not reduce the maximum obtainable score.

    \end{description}
    
\item[Hand type]
An integer $h_i$ assigned to a player $P_i$'s hand by the shared classification rule.
It identifies a recommendation, not the hand's quality.
\cite{cox2015} calls this a \emph{number} or \emph{value} in $[0,7]$,
corresponding to a hat color in the hat-guessing construction.
We use \emph{hand type} to distinguish from card rank and color.

\item[Recommendation]
The best play/discard move to take for a player $P_i$'s next turn,
decoded from hand type $h_i$.

\item[Move]
One of the 3 game moves: hint / play / discard.

\item[Misplay]
When a card played cannot be added to a firework,
it has to be discarded
causing a fuse lost.

\item[Public and private information]
Public information is what all players know.
Private information is what a player deduces from other players' hands.
e.g. Figure~\ref{f:public-info-3p}.

\begin{figure}[ht]
\centering
\includegraphics[width=0.9\columnwidth]{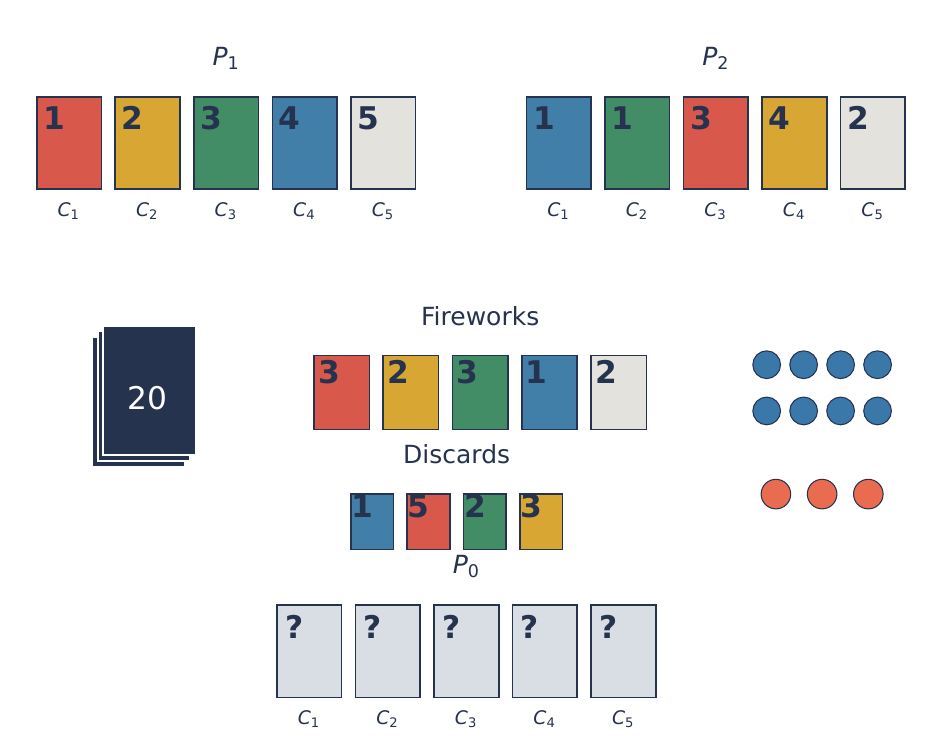}
\caption{Table state in $P_0$'s view.\\
Public information includes
the fireworks, discards, deck count, hint tokens (blue), and fuses (red).
Private information includes hands of $P_1$ and $P_2$.}
\label{f:public-info-3p}
\end{figure}

\item[Cheater / cheating strategy]
A strategy executed by bot players
that are allowed to also see their own hands.

\end{description}

\subsection{Terms borrowed from \cite{hgroup} Conventions}\label{terms-borrowed-from-h-group-conventions}

\begin{description}

\item[Chop]
The card expected to be discarded next.

\end{description}

\subsection{Terms introduced in this paper}\label{terms-introduced-in-this-paper}

\begin{description}

\item[Hint giver]
The player who takes the hint move.

\item[Hint recipient]
The player whose hand the hint points to.

\item[Observer]
Any other player observing the hint.

\item[Hint type]
One of the following,
depending on what reveals:

    \begin{description}
    
    \item[Left-rank]
    $C_1$'s rank.
    
    \item[Left-color]
    $C_1$'s color.
    
    \item[Non-left-rank]
    some other cards' rank, excluding $C_1$.
    \footnote{The hint still identifies every card with the named rank or color.}
    
    \item[Non-left-color]
    some other cards' color, excluding $C_1$.
    
    \end{description}
    
\item[Hint channel]
An integer $H$ computed from the hint recipient's position $P_i$ and the hint type.
It carries the information used to decode each player's hand type;
$H$ itself is not a hand type or recommendation.
We use $M$ to denote the number of possible hint channels,
which depends on the number of players $N$.

\end{description}

\section{Our Strategies}\label{our-strategies}

The overall guidelines of our strategies are:

\begin{description}

\item [Useful info first]
Categorize hands into a fixed number of hand types
that carry the most immediately useful information for the hint recipient.

\item [Hat Principle]
Use this to encode all other players' hand types using possible hint moves.

\item [Safe play]
Always and only play playable cards identified unambiguously from decoding hints.

\item [Hint/discard evaluation]
Choose to hint or to discard with simple heuristics
based on the incomplete card type information received from decoding hints.

\item [Avoid misplays]
These common misplays are identified through simulations: double play, double discard.

\end{description}

Interested readers can use our demo website
to learn, watch, and play any of our proposed strategies interactively.
The strategies are also described systematically in the following sections.

\section{Strategy 1: Simple Recommendation}\label{strategy-1-simple-recommendation}

Like \cite{cox2015}'s Recommendation Strategy,
Simple Recommendation uses one hint
to send a separate recommendation to every other player.
The 3-, 4-, and 5-player variants share one move order
and differ only in their recommendation maps, channel moduli, and rules for when a hint takes priority.

\subsection{Move algorithm}\label{move-algorithm}

Make the first possible move in the following order:

\begin{enumerate}

\item
Follow an unexpired play recommendation.

\item
Give a strong hint.

\item
Follow the current high-priority discard recommendation.

\item
For 5 players, give a medium hint if available.

\item
Follow any remaining 5-player discard recommendation.

\item
Give a weak hint.

\item
Discard $C_1$.
\footnote{
Across 500 games per variant,
the bank had zero hint tokens before 14.3\%, 6.8\%, and 9.8\% of moves for 3-, 4-, and 5-player Simple Recommendation, respectively.
At least one such move occurred in 84.2\%, 52.6\%, and 66.8\% of games.
For 3-player Dynamic, the corresponding frequencies were 10.7\% of moves and 85.2\% of games.
}

\item
Play $C_1$.
\footnote{
This last fallback is only rarely needed
when the hint to give is impossible
(e.g. when all 5 cards are 1s)
and the hint token bank is full,
making discard impossible too.
In 500 games,
this occurred 1, 8, and 1 times across 1, 4, and 1 games for 3-, 4-, and 5-player Simple, respectively.
}

\end{enumerate}

\begin{figure}[ht]
\centering
\includegraphics[width=0.9\columnwidth]{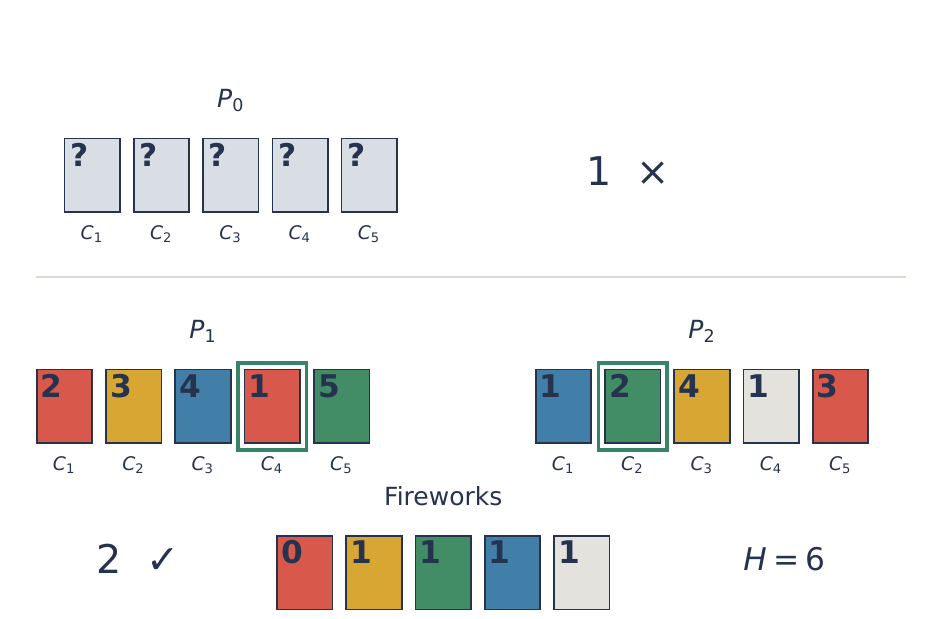}
\caption{Choosing a strong hint.\\
Step~1 finds no stored play recommendation for $P_0$.
With a hint token available.
Step~2 selects channel $H=6$,
creating two distinct new play recommendations (outlined):
$P_1$'s $C_4$ and $P_2$'s $C_2$.
Later steps are not reached.
A firework marked 0 is empty.}
\label{f:move-order}
\end{figure}

Figure~\ref{f:move-order} shows an example.

\subsection{Play-recommendation expiration}\label{play-recommendation-expiration}

A play recommendation expires after the second intervening play attempt.
It expires after the first intervening play attempt
if the team has already lost 2 fuses.
Intervening discards do not age it.

\subsection{Discard recommendation}\label{discard-recommendation}

The visible-hand rule judges the position safe
when the recommendation is created.
Because the owner cannot see the card,
they follow the current recommendation rather than reclassifying their own hidden card.

\subsection{What players remember}\label{what-players-remember}

Players remember the public hints, plays, and discards needed to maintain the convention,
storing only 1 current recommendation for every player.
A new hint replaces the earlier recommendation for every non-giver.
When a player plays or discards, everyone clears that player's recommendation as the hand positions shift.
All players make these updates from the same observed move history.

\subsection{Giving recommendations: the hat principle}\label{giving-recommendations-the-hat-principle}

The hint giver assigns every non-giver a hand type $h_i$.
With $m$ hint channels,
the giver sends $H \equiv \sum_i h_i \pmod M$.
Each other player recovers their own hand type $h_j$
by subtracting the types they can compute for the other non-givers' visible hands.
As in \cite{cox2015}'s hat-guessing construction,
the giver's own hand is excluded from both sums.

$$
h_j \equiv H - \sum_{i\ne j} h_i \pmod M.
$$

\subsection{Expanded hint channels}\label{expanded-hint-channels}

\cite{cox2015} combines rank or color hints with 4 player positions
to obtain 8 hint channels in a 5-player game.
We split each rank or color hint into 2 types:
touching $C_1$ or not touching $C_1$.
The $4$ hint types and $N-1$ other players give $M = 4(N-1)$,
or $8$, $12$, and $16$ channels for 3, 4, and 5 players.
This doubles the nominal channel alphabet,
adding $log_{2}2 = 1$ bit per hint.
For 3 players,
the original 4 channels cannot distinguish all 5 possible play recommendations;
the expanded 8 channels can.

\subsection{Unavailable channels}\label{unavailable-channels}

A non-left-rank or non-left-color channel is unavailable
when all cards in the chosen player's hand have the same rank or color, respectively.
The giver then skips that hint in the move algorithm;
substituting a different channel would make every other player decode the wrong hand type.

A uniformly sampled $k$-card hand has
$50 \choose k$ equally likely subsets of physical cards.
Each of the 5 colors has 10 cards.
So there are $5 {10 \choose k}$ same-color hands.
Ranks 1--5 have 15, 10, 10, 10, and 5 cards,
giving ${15 \choose k} + 3{10 \choose k} + {5 \choose k}$ same-rank hands.
For $k$ = 4 or 5, these events cannot overlap:
no rank-color identity has more than 3 copies.
Therefore,
$$
\begin{array}{ll}
& P(\mbox{same color}\lor\mbox{same rank}) \\
= &
\displaystyle
\frac{8{10 \choose k}+{15 \choose k}+{5 \choose k}}
     {{50 \choose k}}
\\[6pt]
= &
\left\{
\begin{array}{ll}
1.32436\%, & \mbox{if } k=4 \mbox{ (4 or 5 players)},\\
0.23693\%, & \mbox{if } k=5 \mbox{ (3 players)}.
\end{array}
\right.
\end{array}
$$

These describe uniformly dealt full hands,
not the frequency of failed hint attempts during play:
later hands are shaped by earlier moves,
and the unavailable type may not be the channel the giver needs.

\subsection{Algorithm to decide hand type}\label{algorithm-to-decide-hand-type}

\begin{figure}[ht]
\centering
\includegraphics[width=0.9\columnwidth]{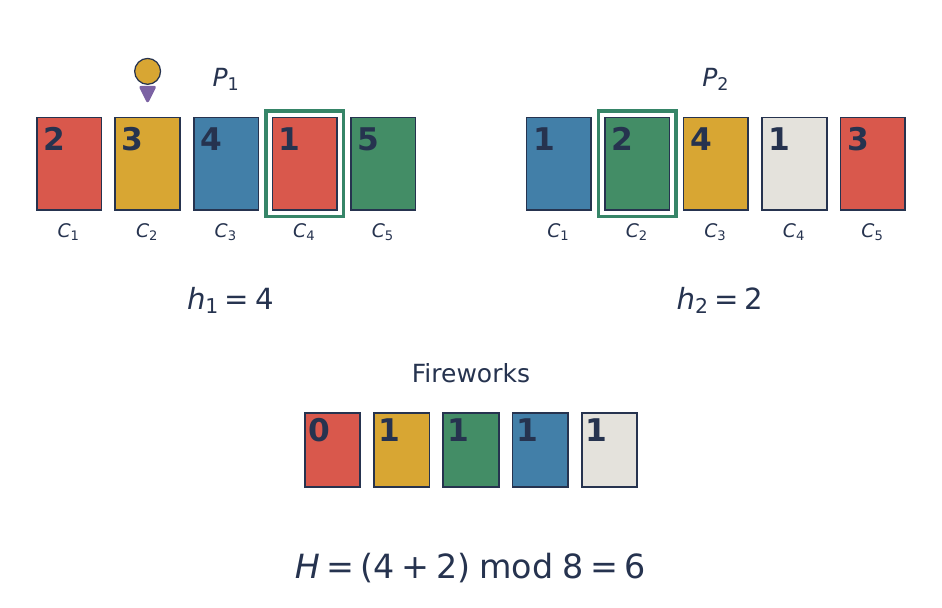}
\caption{Two recommendations from one hint.\\
The board gives hand types $h_1=4$ and $h_2=2$,
recommending the outlined cards.
A yellow hint to $P_1$ touches $C_2$,
encoding $H=6$ through the non-left color channel.
Each observer subtracts the other hand type modulo 8 to recover their own.}
\label{f:encoding-3p}
\end{figure}

Hint giver and observers decide other player's hand type
using only public information and the cards of the hint recipient.
So that every other player seeing the hand can follow Algorithm~\ref{a:hand-type}
to decide its type independently, consistently, and deterministically.
Figure~\ref{f:encoding-3p} shows an example.

\begin{algorithm}[ht]
\caption{Decide hand type}
\label{a:hand-type}
\begin{algorithmic}[1]
\REQUIRE Hand \(C=(C_1,\ldots,C_k)\), public information,
         number of players \(N\)
\ENSURE Hand type \(h\)

\IF{\(\exists i:\ C_i \mbox{ is a playable 5}\)}
    \STATE \textbf{return}
    \(\min\{i : C_i \mbox{ is a playable 5}\}\)
\ELSIF{\(\exists i:\ C_i \mbox{ is playable}\)}
    \STATE \textbf{return}
    \(\min\{i : C_i \mbox{ is playable with minimum rank}\}\)
\ENDIF

\IF{\(N=3\)}
    \IF{the chop is critical}
        \STATE \textbf{return} \(6\)
    \ELSE
        \STATE \textbf{return} \(0\)
    \ENDIF

\ELSIF{\(N=4\)}
    \STATE \textbf{return} the 4-player type in Table~\ref{t:hand-type-4p}

\ELSIF{\(N=5\)}
    \STATE \textbf{return} the 5-player type in Table~\ref{t:hand-type-5p}
\ENDIF
\end{algorithmic}
\end{algorithm}

\subsection{To hint? Or to discard?}\label{when-to-give-a-hint}

A player always play a recommended playable card.
However, to choose between hint and discard is not simple.
In our strategies,
the usefulness of a hint is determined by the recommendation it would create or correct:
\footnote{
They are not additional messages sent to the hint recipient.
}

\begin{description}

\item[New play]
A card gains a play recommendation
that it did not have before the hint.

\item[New discard]
A card gains a discard recommendation
that it did not have before the hint.

\item[Save]
The hint removes or overrides a recommendation
that would play an unplayable card or discard a critical card.

\item[Useful change]
Any new play, new discard, save, or other public information update
that improves the next decision.

\end{description}

Table~\ref{t:hint-strengh} describes how to determine the strength of a hint:
\emph{strong}, \emph{medium}, or \emph{weak}.
Then we compare its strength with the type of the card to be discarded
to determine whether to hint or discard.

\begin{table*}[ht]
\centering
\begin{tabular}{l|l|l|l}
\toprule
\textbf{Players} & \textbf{Strong hint} & \textbf{Medium hint} & \textbf{Weak hint} \\
\midrule
3 or 4 & at least 2 new plays, 1 new discard, or 1 save & & any other \\
5 & 1 save, 2 new plays, 1 useless discard, or at least 2 useful changes. & 1 dispensable discard & any other \\
\bottomrule
\end{tabular}
\caption{Hint strength determination}
\label{t:hint-strengh}
\end{table*}

\subsection{Player-count variants}\label{player-count-variants}

The move algorithm, public information classification rule, and hat calculation are common to all variants.
Table~\ref{t:hint-channels-3p} to Table~\ref{t:hand-type-5p} show the channel maps and decoded meanings
for strategy variants of different player count.

\begin{table}[ht]
\centering
\begin{tabular}{l|ll}
\toprule
\diagbox[]{\textbf{Hint type}}{\textbf{Hint recipient}} & $P_1$ & $P_2$ \\
\midrule
left-rank & 0 & 1 \\
left-color & 2 & 3 \\
non-left-rank & 4 & 5 \\
non-left-color & 6 & 7 \\
\bottomrule
\end{tabular}
\caption{$M=8$ hint channels in 3-player games}
\label{t:hint-channels-3p}
\end{table}

\begin{table}[ht]
\centering
\begin{tabular}{ll}
\toprule
\textbf{Hand type} & \textbf{Recommendation} \\
\midrule
0 & Discard chop. \\
1--5 & Play $C_1$--$C_5$ respectively. \\
6 & Discard the lowest index non-chop. \\
7 & Unused \\
\bottomrule
\end{tabular}
\caption{3-player decoded move meanings}
\label{t:hand-type-3p}
\end{table}

\begin{table}[ht]
\centering
\begin{tabular}{l|lll}
\toprule
\diagbox[]{\textbf{Hint type}}{\textbf{Hint recipient}} & $P_1$ & $P_2$ & $P_3$ \\
\midrule
left-rank & 0 & 1 & 2 \\
left-color & 3 & 4 & 5 \\
non-left-rank & 6 & 7 & 8 \\
non-left-color & 9 & 10 & 11 \\
\bottomrule
\end{tabular}
\caption{$M=12$ hint channels in 4-player games}
\label{t:hint-channels-4p}
\end{table}

\begin{table}[ht]
\centering
\begin{tabular}{l|l}
\toprule
\textbf{Hand type} & \textbf{Recommendation} \\
\midrule
0 & No new move; continue the default. \\
1--4 & Play $C_1$--$C_4$. \\
5--8 & Discard $C_1$--$C_4$. \\
9--11 & Unused \\
\bottomrule
\end{tabular}
\caption{4-player decoded move meanings.}
\label{t:hand-type-4p}
\end{table}

\begin{table}[ht]
\centering
\begin{tabular}{l|llll}
\toprule
\diagbox[]{\textbf{Hint type}}{\textbf{Hint recipient}} & $P_1$ & $P_2$ & $P_3$ & $P_4$ \\
\midrule
left-rank & 0 & 1 & 2 & 3 \\
left-color & 4 & 5 & 6 & 7 \\
non-left-rank & 8 & 9 & 10 & 11 \\
non-left-color & 12 & 13 & 14 & 15 \\
\bottomrule
\end{tabular}
\caption{$M=16$ hint channels in 5-player games}
\label{t:hint-channels-5p}
\end{table}

\begin{table}[ht]
\centering
\begin{tabular}{l|l}
\toprule
\textbf{Hand type} & \textbf{Recommendation} \\
\midrule
0 & No new move; continue the default. \\
1--4 & Play $C_1$--$C_4$. \\
5--8 & Discard a useless $C_1$--$C_4$. \\
9--12 & Discard a dispensable $C_1$--$C_4$. \\
13--15 & Unused \\
\bottomrule
\end{tabular}
\caption{5-player decoded move meanings.}
\label{t:hand-type-5p}
\end{table}

\section{Strategy 2: Dynamic Recommendation}\label{strategy-2-dynamic-recommendation}

Dynamic Recommendation is a 3-player score-maximizing strategy.
Like \cite{cox2015}'s Information Strategy,
it decides later hints on public information retrieved from earlier hints.
We describe its main ideas and algorithms in the following.
They can be similarly applied to 4- and 5- player games.
We chose to implement them for 3-player game
because it is the most difficult variant
with least hint channels available.

\subsection{Additional public information to remember}\label{additional-public-information}

In addition to the public information tracked in the Simple Recommendation strategy,
all players also keep track of these:

\begin{description}

\item[Playability]
Each card can be deduced from \emph{only} public information to be
either \emph{unknown}, \emph{playable}, or \emph{unplayable}.

\item[Is 5?]
Cards have been hinted as known 5 will be remembered.
\footnote{
Note that this does not include cards
that can be deduced to be 5.
Also, to reduce memory burden (for human players),
other ranks of cards will not be remembered.
}
This avoids discarding known 5s;
and also helps end game plays.

\item[Chop]
The position of chop
and its discard-ability:
unknown, useless, dispensable, or critical.
This ensures that
each player knows about each other player's default discard in next turn,
and how necessary it is
to hint to help them update the chop and discard-ability of other cards.

\end{description}

\begin{figure}[ht]
\centering
\includegraphics[width=0.9\columnwidth]{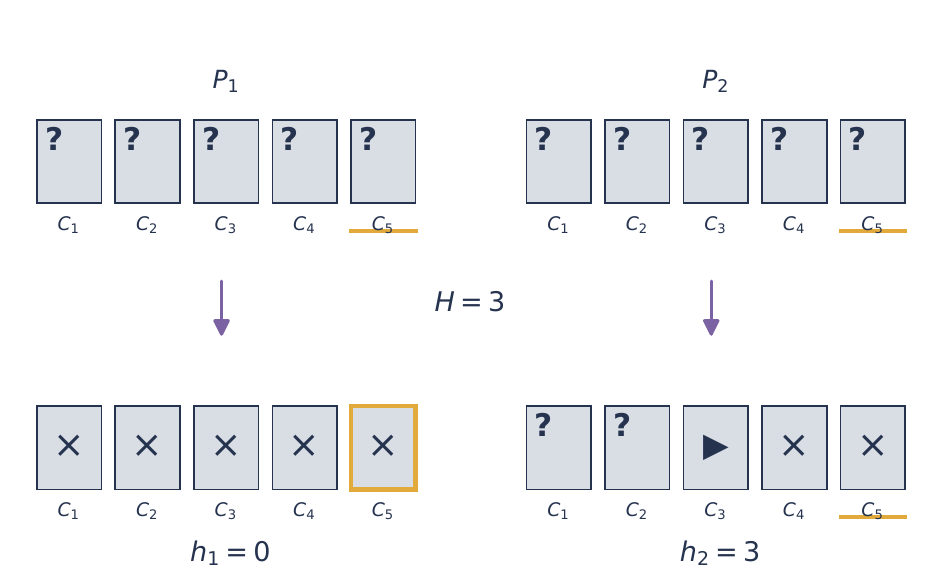}
\caption{Updating Dynamic memory.\\
Initially, all five slots in each hand have unknown playability (?) and the existing chop is $C_5$ (gold underline). Decoding $h_1=0$ confirms $P_1$'s chop (gold outline) and marks all slots unplayable ($\times$). Decoding $h_2=3$ marks $P_2$'s $C_3$ playable (triangle) and newer slots $C_4,C_5$ unplayable. Card identities remain unknown.}
\label{f:dr-information-update}
\end{figure}

These states may change with any game moves.
And the key point that this strategy works is that
players are able to keep these states in-sync with only public information.
Figure~\ref{f:dr-information-update} shows an example of the public information update process.

\subsection{Partition of 8 values}\label{partition-of-8-values}

Let $N$ be the number of unknown positions eligible to play.
Values $1$ through $N$ name them from newest to oldest;
the remaining values name discards from chop.
The peer values are added modulo 8.
Rank or color hints touching old, middle, or newest position bands transmit the residue;
a full-hand touch abandons the convention.

\begin{table}[ht]
\centering
\begin{tabular}{l|ll}
\toprule
\textbf{Example} & \textbf{Play} & \textbf{Discard} \\
\midrule
Opening hand: $N=5$ & 1--5 & 0, 7, 6 \\
$N=2$ unknown positions & 1--2 & 0, 7, 6, 5, 4, 3 \\
Play-closed hand: $N=0$ & None & All 8 values \\
\bottomrule
\end{tabular}
\caption{Dynamic partition of 8 values.}
\label{t:dynamic-partition}
\end{table}

A decoded play marks its position playable;
a decoded discard confirms chop and closes unresolved play positions.
Plays and discards shift the stored position state.
When a successful play opens a new reachable rank,
positions previously marked unplayable return to unknown.

\subsection{Move algorithm}\label{move-algorithm-1}

\begin{enumerate}

\item
Protect the next player's dangerous chop
when a legitimate channel can do so.

\item
Play a previously hinted playable card.

\item
Prefer a good recommendation hint;
use a fine hint only when it beats the known discard.

\item
Discard the current chop.

\item
Use a literal non-convention hint,
preferably the full-hand abandon signal,
when the required Dynamic channel is unavailable.

\end{enumerate}

The implementation distinguishes strong, medium, and weak hints
and adds late-game tempo rules.
Details are available in the code and demo website.

\section{Design choices and trade-offs}\label{design-choices-and-trade-offs}

The extra hand types make a compact recommendation system possible at all 3 player counts.
e.g. In a 3-player game,
8 hand types cover the 5 play recommendations and the discard meanings in Table~\ref{t:hand-type-3p}.
The cost is that
a needed non-left hint is not always legitimate.
Skipping it preserves correct decoding
but can delay a useful recommendation;
if discarding is also illegitimate,
the final fallback is Play $C_1$.

Simple Recommendation limits memory to 1 current recommendation per player.
Replacing or clearing it keeps bookkeeping small.
However, information from earlier hints is not retained.
Dynamic Recommendation takes the opposite approach:
it retains per-card playability labels and chop information,
so a later hint can build on earlier deductions.
In the 3-player simulations,
Dynamic averaged 24.59 compared with Simple's 23.55;
it does not establish that human teams can achieve the same improvement.

\section{Simulation method}\label{simulation-method}

All headline results use 500 games with base seed 42.
So run $i$ uses deck seed $42+i$.
Each row uses standard settings for its player count,
and all seats use the named strategy.
3-player strategies were directly compared on the same 500 decks;
the 4- and 5-player rows use the same seed sequence but different player counts,
and therefore are not head-to-head comparisons with the 3-player rows.

The runner records final score, perfect-game indicator, move count, end reason, and a replay.
The simulator also stops when no further points are possible.

\subsection{The cheater strategy}\label{the-cheater-strategy}

The CommonSenseCheater strategy cheats by seeing all players' hands,
but not future draw deck.
It follows a simple heuristic to decide the move:

\begin{enumerate}
\item Play a playable card.
\item Discard a useless card.
\item Discard a dispensable card.
\item Hint, although teammates do not need the information.
\item Discard a critical card.

\end{enumerate}

\subsection{Implementation}\label{implementation}

The strategies are implemented as Python player classes in a shared game engine.
Each class receives the same information allowed by the game rule.
Whereas the engine validates and simulates all moves returned by players in the whole game.
Only the game engine is able to read the full state of the game and update it.
Thus the framework prevents any players from cheating.
The experiment runner records scores and replays,
which also support the demonstration website.

\section{Results and Analysis}\label{results-and-analysis}

\begin{table*}[ht]
\centering
\begin{tabular}{l|llllll}
\toprule
\textbf{Strategy} & \textbf{Players} & \textbf{Mean} & \textbf{Std. dev.} & \textbf{Games} & \textbf{Perfect games} & \textbf{Win rate} \\
\midrule
Simple Recommendation & 3 & 23.55 & 1.60 & 500 & 182 & 36.4\% \\
Simple Recommendation & 4 & 23.65 & 1.86 & 500 & 213 & 42.6\% \\
Simple Recommendation & 5 & 23.03 & 1.79 & 500 & 115 & 23.0\% \\
Dynamic Recommendation & 3 & 24.59 & 1.37 & 500 & 385 & 77.0\% \\
\cite{cox2015} Recommendation & 5 & 23.00 & N/A & $10^6$ & N/A & ${\approx}16\%$ \\
\cite{cox2015} Information & 5 & 24.68 & N/A & $10^6$ & N/A & ${\approx}76\%$ \\
\cite{cox2015} Cheating & 5 & 24.87 & N/A & $10^6$ & N/A & ${\approx}91\%$ \\
CommonSenseCheater & 3 & 24.94 & 0.28 & 500 & 475 & 95.0\% \\
CommonSenseCheater & 4 & 24.85 & 0.48 & 500 & 448 & 89.6\% \\
CommonSenseCheater & 5 & 24.79 & 0.53 & 500 & 416 & 83.2\% \\
\bottomrule
\end{tabular}
\caption{Our results and reference values from \cite{cox2015}}
\label{t:results}
\end{table*}

The 3 Simple Recommendation variants produced mean scores above 23
at all 3 supported player counts.
These means should not be read as a ranking of player counts
because hand size, deck tempo, recipient count, and move space change with the rules.
Their role is to show that
the same design for human play can be adapted without sacrificing exact legitimate hints.

\begin{figure}[ht]
\centering
\includegraphics[width=\linewidth,height=.43\textheight,keepaspectratio]{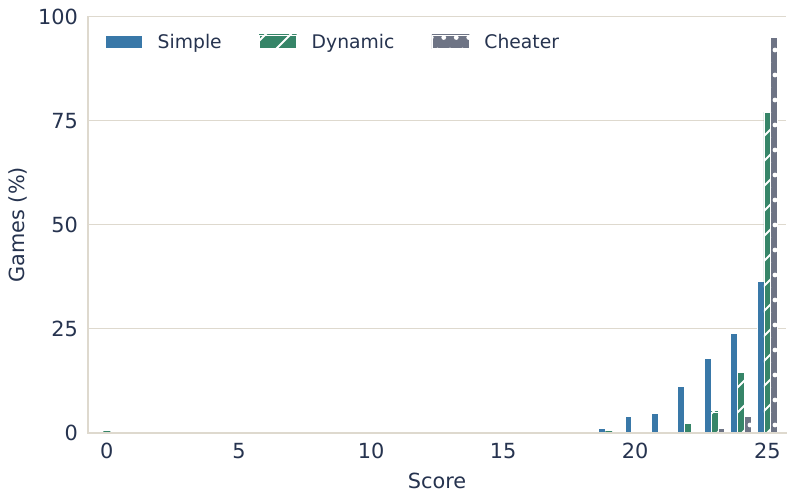}
\caption{Score distributions on 500 matched 3-player decks.\\
Three lost fuses score zero,
including one Dynamic game.
The Cheater sees its own cards
and is a full-information benchmark,
not a legitimate convention.}
\label{f:score-3p}
\end{figure}

Within the paired 3-player comparison (Figure~\ref{f:score-3p}),
Dynamic Recommendation improved the mean by 1.04 points over Simple Recommendation
and raised the win rate from 36.4\% to 77.0\%.
It scored higher on 287 decks,
equal on 184,
and lower on 29.
One Dynamic game lost all 3 fuses
and therefore scored zero.

\subsection{Comparison with a full-information benchmark}\label{comparison-with-a-full-information-benchmark}

\begin{figure}[ht]
\centering
\includegraphics[width=\columnwidth]{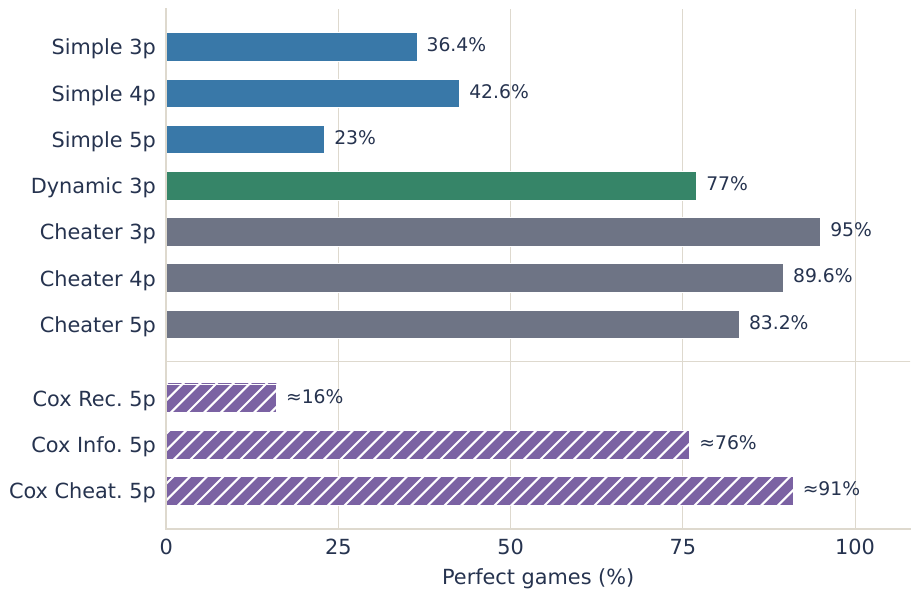}
\caption{Perfect-game rates across strategies.\\
Solid bars use our 500-game batches.
Hatched bars show approximate published rates from \cite{cox2015}'s one million 5-player games:
Recommendation, Information, and Cheat.
These separate experiments are contextual comparisons,
not matched-deck tests.}
\label{f:win-rates}
\end{figure}

Against this benchmark,
3-player Simple trails by 1.39 points and Dynamic by 0.35.
Dynamic therefore closes 1.04 points,
or 75\% of the Simple-to-benchmark gap to this heuristic full-information benchmark.
4- and 5-player Simple trail their same-player-count benchmarks by 1.20 and 1.75 points.
The benchmark's win rates are 95.0\%, 89.6\%, and 83.2\%,
clarifying how much room remains after removing the own-hand information barrier.
See Figure~\ref{f:win-rates}.

\subsection{Comparison with \cite{cox2015}}\label{comparison-with-cox-2015}

Table~\ref{t:results} places our simulations and \cite{cox2015}'s published results in one comparison.
\cite{cox2015} reported means 23.00 for Recommendation, 24.68 for Information, and 24.87 for a cheating benchmark
over one million 5-player games.
They do not report standard deviations or exact perfect-game counts for these rows.
Figure 7 in their paper labels win rate as approximately 16\%, 76\%, and 91\% respectively,
without providing exact number of perfect games.
Our main contribution is the 3- and 4-player Simple variants,
which average 23.55 and 23.65.
\cite{cox2015}'s Information Strategy improves 1.68 points over Recommendation,
while our 3-player Dynamic Recommendation improves 1.04 points over 3-player Simple.
We did not reproduce \cite{cox2015}'s Recommendation result in our local implementation.
So the published values provide cross-study context rather than a head-to-head ranking.

\subsection{Analysis on games not achieving perfect score}\label{analysis-on-games-not-achieving-perfect-score}

We assign each non-perfect game to the first applicable category below.
This priority makes the counts non-overlapping;
losing a needed card and running out of turns can otherwise occur in the same game.

\begin{description}

\item[Misplays]
The game ended after its third unsuccessful play.

\item[Lost critical]
With fuses remaining, a discard or failed play removed the final copy of a rank
still needed for a firework.

\item[Tempo]
Neither of the above occurred,
But the final round ended below 25.
Every such game in this run still had at least one playable card in a hand.

\end{description}

We designed and evolved the presented strategies with these 3 reasons in mind:

\begin{description}

\item[Misplays]
Because players never play blindly with any of our strategies,
the only time a play may be unsuccessful is
when a previous hint has identified 2 of the same card in 2 different players' hands as playable,
causing ``double play''.
Note that it is impossible for the hint giver to treat either one of the cards as unplayable,
because the 2 players holding this same card cannot see their own hands
and are unable to apply the same special treatment.
We reduce the risk of ``double play''
by assigning lower strength to hints
that may cause this in the Dynamic Recommendation strategy;
and avoid losing all 3 fuses altogether in the Simple Recommendation strategy
by never making consecutive plays
when there's only one fuse left.

\item[Lost critical]
We reduce the risk of discarding critical cards
by preferring to discard cards
that are known to be dispensable in the move algorithm;
and to recommend discarding cards
that are useless, dispensable, or more likely to become dispensable.

\item[Tempo]
We find that the right tempo is most difficult to achieve in games:
if the players always prioritize identifying playable cards and play them out,
the game often enters a state with no hint tokens left,
and players may be forced to discard cards without enough information,
risking them being critical;
on the other hand,
if the players prioritize discarding useless or dispensable cards,
the game often ends up running out of tempo.
We adjusted the order of the moves
to take to balance the tempo based on the simulation results achieved.

\end{description}

\begin{figure}[ht]
\centering
\includegraphics[width=\columnwidth]{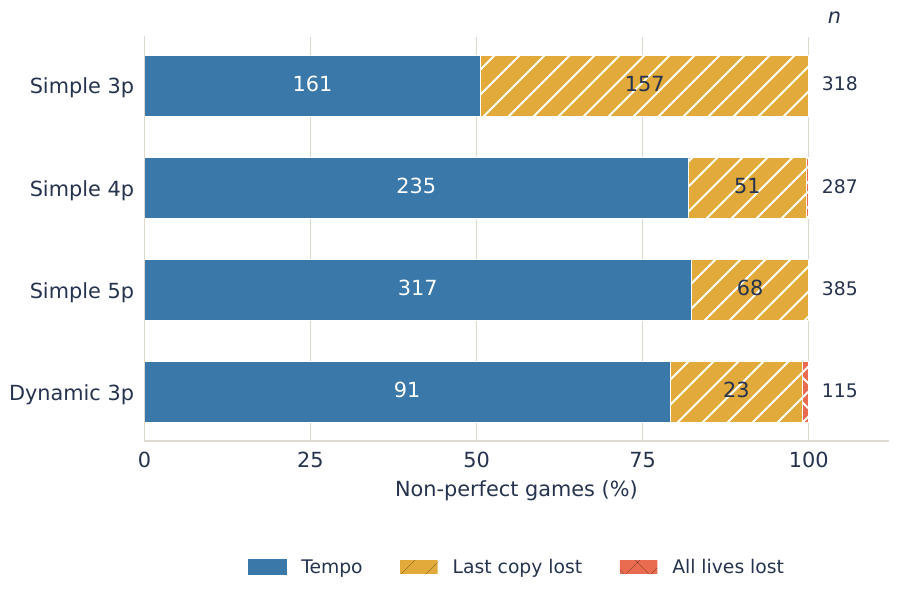}
\caption{Outcomes of non-perfect games.\\
Bar widths show percentages;
internal labels are counts
and $n$ is the number of non-perfect games.
Categories are assigned in order:
all fuses lost,
a needed last copy lost,
otherwise tempo.
Simple 4-player and Dynamic each have one all-fuses-lost game.
The categories describe outcomes rather than establish their causes.}

\label{f:why-non-perfect}
\end{figure}

As Figure~\ref{f:why-non-perfect} shows,
\emph{tempo} is the largest category:
161 of 318 non-perfect 3-player Simple games (50.6\%),
235 of 287 4-player Simple games (81.9\%),
317 of 385 5-player Simple games (82.3\%),
and 91 of 115 Dynamic games (79.1\%).
Correspondingly,
\emph{Lost critical} attribute to 157, 51, 68, and 23 games;
and \emph{misplays} attribute to 0, 1, 0, and 1.
These counts cover every non-perfect game,
rather than only decks on which the matched cheater reached 25.
They describe outcomes rather than identify which earlier decision caused each missing point.

\section{Conclusion}\label{conclusion}

This paper extends \cite{cox2015}'s Recommendation Strategy to 3, 4, and 5 players 
by doubling the nominal hint channels
through left versus non-left hint types.
In simulation,
the Simple Recommendation scores $>23$ on averages at every player count;
whereas a stateful Dynamic Recommendation raises the 3-player mean to 24.59 with 77.0\% win rate.
These results demonstrate the computational promise of positional hint conventions
and the applicability to human players.

\section{Future work}\label{future-work}

\begin{description}

\item[Improvements]
Utilize unused hint channels.
Extend Dynamic Recommendation to 4- and 5-player.
Evaluate simpler thresholds and reduced-state Dynamic variants.

\item[Statistical validation]
Freeze the strategies
and run a much larger (maybe $10^6$ games matching \cite{cox2015}) evaluation
and report confidence intervals.

\item[Human evaluation]
Test Simple Recommendation and Dynamic Recommendation with human teams.
Measure learning time, decoding errors, memory burden, scores, and subjective workload.

\item[Robustness]
Study what happens when one player mis-remembers or mis-decodes a recommendation.

\item[Ablation]
isolate the contribution of expanded channels, recommendation expiration, hint-strength categories, and late-game rules.

\item[Theory]
Characterize unavailable-channel probability
and give correctness guarantees for synchronized decoding.

\end{description}
\section*{Acknowledgments}
I thank my family for their support throughout this project:
my father for helping with the coding and drafting,
my mother for helping with planning,
and my brothers for play testing the conventions in human games.

\bibliographystyle{arxiv-minimal}
\bibliography{Wan}

@article{cox2015,
 author={Christopher Cox and Jessica De Silva and Philip Deorsey and Franklin H. J. Kenter and Troy Retter and Josh Tobin},
 title={How to Make the Perfect Fireworks Display: Two Strategies for {Hanabi}},
 journal={Mathematics Magazine}, volume={88}, number={5}, year={2015}, pages={323--336},
 doi={10.4169/math.mag.88.5.323}, url={https://doi.org/10.4169/math.mag.88.5.323},
 note={Implementation: \url{https://github.com/rjtobin/HanSim}}}

@inproceedings{bouzy2017,
 author={Bruno Bouzy}, title={Playing {Hanabi} Near-Optimally},
 booktitle={Advances in Computer Games (ACG 2017)}, year={2017},
 doi={10.1007/978-3-319-71649-7_5}, url={https://doi.org/10.1007/978-3-319-71649-7_5}}

@article{lerer2020,
 author={Adam Lerer and Hengyuan Hu and Jakob Foerster and Noam Brown},
 title={Improving Policies via Search in Cooperative Partially Observable Games},
 journal={AAAI-20 Technical Tracks 5}, volume={34}, number={05}, year={2020},
 doi={10.1609/aaai.v34i05.6208}, url={https://doi.org/10.1609/aaai.v34i05.6208}}

@misc{rules,
 author={Antoine Bauza},
 title={Official {Hanabi} rule},
 howpublished={\url{https://rnrgames.com/Content/RRGames/images/ProductRules/hanabiRules.pdf}},
 year={2013},
 note="Accessed: 2026-09-26"}

@inproceedings{yao2025,
 author={Jianzhu Yao and Kevin Wang and Ryan Hsieh and Haisu Zhou and Tianqing Zou and Zerui Cheng and Zhangyang Wang and Pramod Viswanath},
 title={{SPIN-Bench}: How Well Do {LLMs} Plan Strategically and Reason Socially?},
 booktitle={COLM 2025}, year={2025}, url={https://arxiv.org/abs/2503.12349}}

@inproceedings{dizdarevic2025,
 author={Tin Dizdarević and Ravi Hammond and Tobias Gessler and Anisoara Calinescu and Jonathan Cook and Matteo Gallici and Andrei Lupu and Jakob Nicolaus Foerster},
 title={Ad-Hoc Human-AI Coordination Challenge},
 booktitle={Proceedings of the 42nd International Conference on Machine Learning},
 series={PMLR}, volume={267}, pages={13900--13937}, year={2025},
 url={https://proceedings.mlr.press/v267/dizdarevic25a.html}}

@article{bredell2025,
 author={Francois Bredell and Herman A. Engelbrecht and J. C. Schoeman},
 title={Augmenting the action space with conventions to improve multi-agent cooperation in {Hanabi}},
 journal={Auton Agent Multi-Agent Syst}, volume={39}, pages={28}, year={2025},
 doi={10.1007/s10458-025-09709-5}, url={https://doi.org/10.1007/s10458-025-09709-5}}

@misc{hgroup,
 author={H-Group},
 title={H-Group Conventions},
 howpublished={\url{https://hanabi.github.io/}},
 year={2026},
 note="Accessed: 2026-09-26"}

@misc{wu,
 author={Jeff Wu},
 title={Simulations of {Hanabi} strategies},
 howpublished={\url{https://github.com/WuTheFWasThat/hanabi.rs}},
 year={2023},
 note="Accessed: 2026-09-26"}

@misc{odwyer,
 author={Arthur O'Dwyer},
 title={Framework for writing bots that play {Hanabi}},
 howpublished={\url{https://github.com/Quuxplusone/Hanabi}},
 year={2019},
 note="Accessed: 2026-09-26"}

@article{bard2020,
 author={Nolan Bard and Jakob N. Foerster and Sarath Chandar and Neil Burch and Marc Lanctot and H. Francis Song and Emilio Parisotto and Vincent Dumoulin and Subhodeep Moitra and Edward Hughes and Iain Dunning and Shibl Mourad and Hugo Larochelle and Marc G. Bellemare and Michael Bowling},
 title={The {Hanabi} Challenge: A New Frontier for {AI} Research},
 journal={Artificial Intelligence}, volume={280}, pages={103216}, year={2020},
 doi={10.1016/j.artint.2019.103216}, url={https://doi.org/10.1016/j.artint.2019.103216}}

@article{perrotin2025,
 author={Elise Perrotin}, title={A Logical Analysis of {Hanabi}},
 journal={Proceedings of the AAAI Conference on Artificial Intelligence},
 volume={39}, number={14}, year={2025}, pages={15118--15125},
 doi={10.1609/aaai.v39i14.33658}, url={https://doi.org/10.1609/aaai.v39i14.33658}}

@misc{hanabi-league,
 author={{The Hanabi Pro Hunting League}},
 title={The Hanabi Pro Hunting League},
 howpublished={\url{https://hanabi-league.com/}},
 year={2024},
 note="Accessed: 2026-09-26"}

\end{document}